\documentclass[letterpaper]{article} 
\usepackage[preprint]{aaai2027}  
\usepackage{booktabs}
\usepackage{multirow}
\usepackage{makecell}
\usepackage{adjustbox}
\usepackage{booktabs}
\usepackage{multirow}
\usepackage{makecell}
\usepackage{tabularx}
\usepackage{array}
\usepackage{booktabs}
\usepackage{booktabs}
\usepackage{multirow}
\usepackage{makecell}
\usepackage{tabularx}
\usepackage{array}
\usepackage{amsmath}
\usepackage{amssymb}
\newcolumntype{Y}{>{\centering\arraybackslash}X}

\usepackage[hyphens]{url}  
\usepackage{graphicx} 
\usepackage{natbib}  
\usepackage{caption} 
\usepackage{algorithm}
\usepackage{algpseudocode}\algrenewcommand\algorithmicrequire{\textbf{Input:}}\algrenewcommand\algorithmicensure{\textbf{Output:}}
\usepackage{amsmath}
\usepackage{newfloat}
\usepackage{listings}
\DeclareCaptionStyle{ruled}{labelfont=normalfont,labelsep=colon,strut=off} 
\floatstyle{ruled}
\newfloat{listing}{tb}{lst}{}
\floatname{listing}{Listing}

\usepackage{booktabs}

\title{Guiding Unified Multimodal Models to Generate Images from Long Prompts}
\author{Hao Zhang\textsuperscript{1}\equalcontrib, Jiaxin Qi\textsuperscript{2}\equalcontrib, Jianqiang Huang\textsuperscript{2}\corresponding}\affiliations{\textsuperscript{1}Hangzhou Institute for Advanced Study, University of Chinese Academy of Sciences\\\textsuperscript{2}Computer Network Information Center, Chinese Academy of Sciences\\\texttt{zhanghao267@mails.ucas.ac.cn}, \texttt{jxqi@cnic.cn}, \texttt{jqhuang@cnic.cn}}

\begin{document}

\maketitle

\begin{abstract}
Long prompts enable user control over content-rich image generation, but modern generators often fail to satisfy all requested constraints as prompt complexity increases. A common remedy is to decompose a complex prompt into simpler conditions, reducing the visual constraints to be realized in a single generation pass. 
However, by decomposing prompts without considering the generator's capacity, these methods cannot determine whether the resulting conditions are simple enough for reliable generation. 
The core challenge is that this capacity is difficult to quantify both theoretically, due to the lack of a clear mathematical definition, and practically, because its estimation requires repeated full-image generation followed by post-hoc evaluation.
In this paper, based on extensive empirical and statistical analyses, we uncover two key properties: 
confidence in visual tokens indicates generation quality, and a short visual-token prefix largely constrains subsequent generation in Unified Multimodal Models (UMMs).
Building on these findings, we propose \textbf{C}apacity-\textbf{A}ware \textbf{P}rompt
\textbf{D}ecomposition (CAPD), a training-free framework that uses early-token confidence to identify a capacity-compatible condition for decomposing long prompts, then combines this condition with the complete prompt through capacity-referenced residual guidance. 
Experiments across multiple long-prompt generation benchmarks show that CAPD consistently improves generation quality and prompt adherence, with comprehensive ablations validating the contribution of each component. These results establish capacity awareness as an effective principle for improving the reliability of long-prompt image generation.
\end{abstract}


\section{Introduction}


\begin{figure}[!t]
    \centering
    \includegraphics[width=\columnwidth]{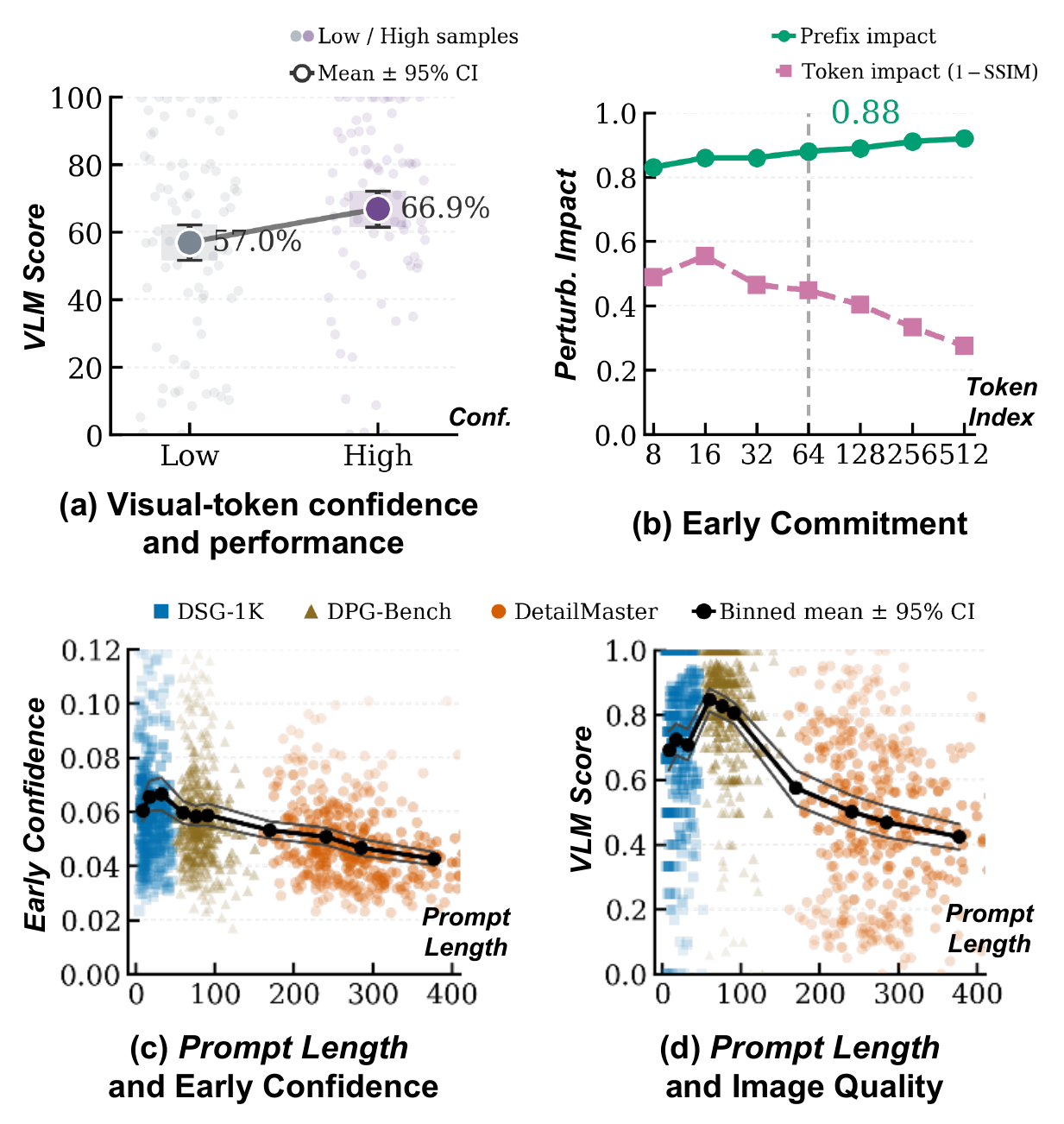}
    \caption{
    Visual-token confidence as an indicator of image-generation capacity. (a) High-confidence generations yield higher instruction-following scores among prompts of similar length. (b) Perturbation impact across token indices highlights an early commitment phase where leading tokens dictate the overall trajectory variation. (c, d) Visual-token confidence and post-hoc evaluation display a synchronized rise-and-fall pattern alongside scaling prompt length.
    }
    \label{fig:motivation}
\end{figure}


Modern text-to-image models have become increasingly capable of following detailed natural-language instructions and synthesizing content-rich scenes~\cite{saharia2022photorealistic,yu2022scaling}. However, this capability remains limited as prompts become increasingly complex, involving multiple objects, attributes, spatial relations, and interactions; under such conditions, models still fail to satisfy all requested constraints~\cite{huang2023t2icompbench,wu2024conceptmix}.
Recent approaches alleviate this limitation by decomposing complex instructions into simpler conditions and composing their effects across regions or generation stages, thereby reducing the number of visual constraints that must be realized in a single pass to avoid exceeding the generator's capacity~\cite{wang2024divide,yang2024mastering}.
Yet, because existing methods do not account for how much a model can reliably realize in one pass, they cannot answer a fundamental question: to what extent should a prompt be decomposed? If a prompt is decomposed too coarsely, an individual condition may still exceed the model's generation capacity, causing a branch-level failure that cannot be recovered during the subsequent composition stage. Conversely, overly fine decomposition requires more generation passes and makes composition increasingly difficult, potentially weakening or omitting content contributed by individual branches. Therefore, effective and efficient decomposition requires controlling its granularity, which first requires identifying the model's single-pass generation capacity.                          

However, identifying this capacity presents both conceptual and practical challenges. Conceptually, generation capacity cannot be characterized by context-window size or input-token limits, because a model may accept an entire instruction yet fail to jointly realize its visual requirements, while prompts of similar length may differ substantially in generation difficulty. 
Instead, capacity defines a model- and prompt-dependent boundary on the combinations of visual constraints that can be reliably realized, for which no clear mathematical formulation currently exists. 
Practically, this boundary is latent and cannot be directly observed from the generator. A straightforward estimate would require generating a complete image for each candidate decomposition and employing a Vision-Language Model (VLM) judge to evaluate whether the condition has been satisfied~\cite{cho2024dsg,wang2025unifiedreward}. 
Repeating this process across candidates incurs substantial computational cost, rendering the generation capability estimation infeasible. These conceptual and practical limitations explain why existing long-prompt decomposition methods largely overlook generation capacity, motivating an efficient and model-intrinsic mechanism to estimate capacity before full-image generation.

Motivated by this quest for an efficient capacity estimator, we closely examine autoregressive Unified Multimodal Models (UMMs) and find that their visual-token confidence provides a model-intrinsic indicator of image-generation capacity. As illustrated in Figure~\ref{fig:motivation}(a), among prompts of comparable
length, high-confidence generations achieve substantially better post-hoc instruction-following scores than low-confidence generations ($66.9\%$ vs. $57.0\%$), showing that confidence captures generation quality.
Although analyzing visual-token confidence avoids the pixel-space image decoding and post-hoc VLM evaluations of full-image methods, relying on the complete trajectory remains computationally expensive since it requires generating the complete visual-token sequence.
We therefore investigate whether the consequential state of generation can be captured from early visual tokens. Our second finding is that autoregressive image generation exhibits an early commitment phase.
Figure~\ref{fig:motivation}(b) shows that a short visual-token prefix exerts a dominant influence on the subsequent trajectory, while the final-image effect of perturbing an individual token generally weakens at later positions. The most consequential state of the generation process can therefore be examined from an early prefix rather than from the complete sequence, motivating us to test whether confidence within this early window retains the generation-quality signal of the full trajectory.

Bridging this early commitment phase to capacity estimation, Figure~\ref{fig:motivation}(c, d) verifies this connection by tracing early visual-token confidence and post-hoc instruction-following performance as prompt length increases. Crucially, both metrics exhibit a shared trend---initially rising and then declining. When a prompt contains few constraints, it leaves many plausible visual realizations, resulting in a diffuse token distribution and limited content for the VLM judge to verify. 
Adding constraints initially narrows the generation space and provides richer verifiable content. While these constraints remain within the model's capacity, both early confidence and the post-hoc score improve. 
Beyond their respective turning regions, additional constraints become increasingly difficult to realize jointly, causing confidence to weaken and instruction-following performance to decline.
The peak locations need not coincide because token confidence measures generation-time certainty, whereas post-hoc evaluation measures semantic adherence after decoding. Their shared rise-and-fall pattern confirms that early confidence retains the generation-quality signal needed for capacity estimation. Consequently, we establish early visual-token confidence as a practical and model-intrinsic indicator of whether a given prompt exceeds the model's generation capacity.

Building on this early capacity indicator, we propose \textbf{C}apacity-\textbf{A}ware \textbf{P}rompt \textbf{D}ecomposition (CAPD), a training-free framework that uses generation capacity to determine decomposition granularity. CAPD represents the complete prompt as ordered instruction units and performs confidence-guided beam search over their deletion, stopping at the smallest depth containing a condition that satisfies a calibrated feasibility threshold. It thereby enters the model's reliable regime while preserving as much of the prompt as possible.
Because the reduced condition may omit required content, CAPD uses it as a reference rather than a replacement for the complete prompt.
At each generation step, the capacity-feasible and complete-prompt branches share the same visual-token history, and their raw-logit difference captures the steering introduced by the omitted requirements.
Adding this residual back to the capacity-feasible reference restores omitted requirements while retaining its more reliable generation state. The two branches share every sampled token and produce only one visual trajectory, allowing CAPD to preserve the original autoregressive process with all model parameters frozen.

Experiments across multiple long-prompt benchmarks show that CAPD consistently improves generation quality and prompt adherence.
Ablations show that its gains concentrate on prompts identified as exceeding the reliable capacity regime, while already feasible prompts remain unchanged, confirming that early confidence determines when decomposition is needed.
Generating from the feasible condition alone loses required content, whereas unconditional and randomly reduced references remain less effective, showing that both the capacity-aligned reference and full-prompt residual are necessary. Further analyses verify that a short prefix provides a low-cost capacity signal and that thresholding and residual guidance balance feasibility with semantic preservation.
Together, these results support capacity awareness as a principle for long-prompt image generation.

Our contributions are summarized as follows:

\begin{itemize}
    \item We identify generation capacity as a missing criterion in long-prompt
    decomposition: without accounting for the model- and prompt-dependent
    single-pass capacity, existing methods cannot determine an appropriate
    decomposition granularity.

    \item Through empirical and statistical analyses of autoregressive UMMs, we
    find that visual-token confidence reflects generation quality and that a
    short prefix largely constrains subsequent generation, enabling capacity to
    be estimated before full-image generation.

    \item We propose CAPD, a training-free framework that combines
    confidence-guided capacity-aware decomposition with capacity-referenced
    residual guidance. Experiments across long-prompt benchmarks and controlled
    ablations validate both components and the resulting capacity-aware
    generation principle.
\end{itemize}
\section{Related Work}

\textbf{Long-Prompt and Compositional Image Generation.}
Compositional text-to-image generation remains challenging when prompts combine
multiple objects, attributes, and relationships, as demonstrated by benchmarks
such as T2I-CompBench and ConceptMix
\cite{huang2023t2icompbench,wu2024conceptmix}.
Existing methods improve compositional control by converting natural-language
instructions into explicit intermediate structures.
LLM-grounded Diffusion, VPGen, and LayoutGPT translate prompts into object or
layout plans
\cite{lian2023llmgrounded,cho2023visual,feng2023layoutgpt},
whereas CompAgent and RPG decompose complex generation into object-level or
region-level subproblems and use planning or iterative correction to compose
the final output
\cite{wang2024divide,yang2024mastering}.
These approaches establish the value of decomposition and structured planning.
However, their decomposition is primarily determined by semantic or spatial
structure, rather than by a generator-intrinsic criterion indicating whether a
candidate condition is reliably realizable.
Our work addresses this missing criterion by using the model's realization
capacity to determine when decomposition should stop.

\textbf{Unified Multimodal Autoregressive Models.}
Discrete-token autoregressive image generation was established by models such as
DALL-E and Parti, which formulate image synthesis as sequence prediction over
visual tokens
\cite{ramesh2021zero,yu2022scaling}.
Recent unified multimodal models extend this paradigm by jointly modeling
language and visual content within token-based architectures.
Chameleon and Emu3 use early-fusion or next-token modeling over mixed-modal
sequences
\cite{chameleon2024,wang2024emu3},
while Janus, VILA-U, and X-Omni further develop unified understanding and
generation with autoregressive visual tokens
\cite{wu2024janus,wu2025vilau,geng2025xomni}.
These models expose a conditional prediction distribution at every visual-token
step, enabling process-level analysis of image generation.
Unlike prior work focused on improving tokenizers, architectures, training, or
post-training, CAPD uses these intermediate distributions to estimate the
prompt-conditioned realization boundary without modifying model parameters.

\textbf{Inference-Time Guidance and Scaling.}
Inference-time methods improve generation without retraining the base model.
Classifier-free guidance combines conditional and unconditional predictions to
strengthen semantic conditioning
\cite{ho2022classifierfree},
while Best-of-$N$ sampling and candidate reranking search for stronger outputs
using additional generation compute and, optionally, learned preference scorers
\cite{xu2023imagereward,park2025gridar}.
Reward-based methods such as ReNO instead optimize the initial noise of
diffusion models during inference
\cite{eyring2024reno}.
More closely related to autoregressive image generation, GridAR progressively
explores and prunes partial visual trajectories, whereas ScalingAR uses
visual-token entropy to terminate low-confidence trajectories and schedule
guidance
\cite{park2025gridar,chen2025scalingar}.
These methods optimize decoding after the full input condition has been fixed.
In contrast, CAPD uses early prediction confidence to determine whether the
condition itself is feasible and adapts the prompt decomposition before using
the resulting condition to guide full-prompt generation.
\section{Method}

\begin{figure*}[t]
    \centering
    \includegraphics[width=\textwidth]{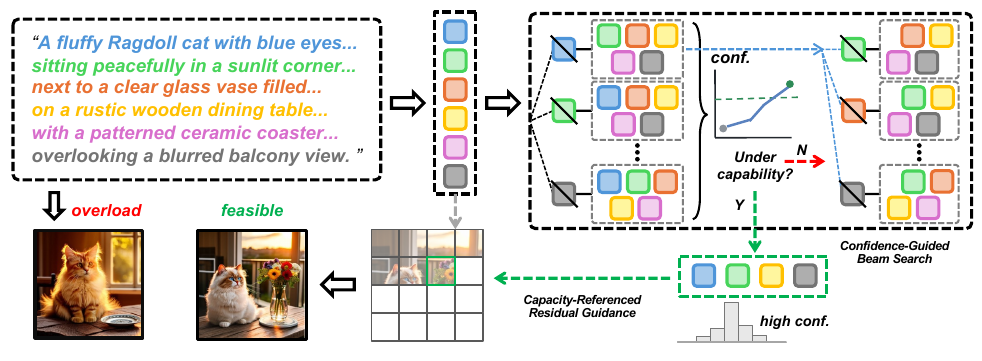}
\caption{
\textbf{Overview of our method.}
Direct decoding of a long prompt $P$ may exceed the generator's reliable
realization regime.
CAPD represents $P$ as ordered instruction units and performs
confidence-guided beam search over order-preserving unit deletions to obtain a
minimally reduced capacity-feasible condition $P_s$.
During autoregressive generation, $P_s$ serves as a reliable reference while
$P$ remains the semantic target; the two branches share the same visual-token
history and are combined through capacity-referenced residual guidance.
}
\label{fig:framework}
\end{figure*}

\subsection{Preliminaries}

Given a complete long prompt \(P\), a frozen discrete autoregressive Unified Multimodal Model (UMM) generates an image as a sequence of visual tokens \(z_{1:T}=(z_1,\ldots,z_T)\), factorized as 
\begin{equation} p_\theta(z_{1:T}\mid P) = \prod_{t=1}^{T} p_\theta(z_t\mid P,z_{<t}), \label{eq:ar_generation} \end{equation} 
where \(P\) is the textual condition, \(z_{<t}=(z_1,\ldots,z_{t-1})\) denotes the previously generated visual tokens, and \(p_\theta\) is the model's conditional distribution over the next visual token.

To construct a controllable decomposition space, we represent the complete prompt as an ordered sequence of \(m\) coherent instruction units, $ P=(u_1,\ldots,u_m)$, where each unit \(u_i\) specifies a semantically complete portion of the requested visual content. For a deletion set \(S\subseteq\{1,\ldots,m\}\), we define the corresponding reduced condition as $ P_S=(u_i)_{i\notin S}$, where the original relative order of the retained units is preserved. The resulting decomposition space is \begin{equation} \mathcal{P}(P) = \left\{ P_S \,\middle|\, S\subseteq\{1,\ldots,m\} \right\}. \label{eq:decomposition_space} \end{equation}

Our objective is to identify the reduced condition that remains within the model's reliable generation regime while preserving as much of the complete prompt as possible.

\subsection{Our method: CAPD}

\noindent\textbf{Overview.}
As illustrated in Figure~\ref{fig:framework}, CAPD realizes the above objective
in three steps.
First, it estimates the feasibility of each reduced condition \(P_S\) from
confidence over a short visual-token prefix.
Second, it searches \(\mathcal{P}(P)\) for a feasible condition that removes
the fewest instruction units, using confidence to select among candidates with
the same deletion depth.
Third, CAPD retains \(P\) as the semantic target and uses the selected
condition as a capacity-compatible reference.
Capacity-referenced residual guidance combines their predictions along a shared
visual-token history to generate a single trajectory.

\smallskip
\noindent\textbf{Early Confidence Indicator.}
For a condition \(P\), let
\(\pi_t^P(v)=p_\theta(z_t\!=\!v\mid P,z_{<t})\) denote the predictive probability of
visual token \(v\in\mathcal{V}_{\mathrm{img}}\) at step \(t\).
We define the step-wise confidence as the exponentiated negative entropy of this
distribution:
\begin{equation}
q_t(P)=\exp\bigl(\sum_{v\in\mathcal{V}_{\mathrm{img}}}
\pi_t^P(v)\log \pi_t^P(v)\bigr).
\label{eq:step_confidence}
\end{equation}
For an early visual-token prefix of length \(N\), we aggregate the step-wise
scores by their geometric mean and normalize against the uniform-distribution
baseline:
\begin{equation}
C_N(P)=\frac{
\exp\left(
\frac{1}{N}\sum_{t=1}^{N}\log q_t(P)
\right)-1/V
}{1-1/V},
\label{eq:early_confidence}
\end{equation}
where \(V\!=\!\left|\mathcal{V}_{\mathrm{img}}\right|\) is the size of the
visual-token vocabulary. The prefix is generated autoregressively under \(P\),
and each \(\pi_t^P\) is evaluated on the corresponding generated history
\(z_{<t}\).

We calibrate a model-specific threshold \(\tau\) once from the transition
between early confidence and instruction-following performance on held-out
prompts. A condition is capacity-compatible when $C_N(P)\ge\tau$.
This criterion provides an operational boundary for reliable generation rather
than an absolute measure of model capacity.

\smallskip
\noindent\textbf{Capacity-Aware Prompt Decomposition.}
Given the capacity criterion, CAPD seeks a condition that enters the
reliable generation regime after removing as few instruction units as possible.
We first determine the minimum deletion depth:
\begin{align}
d^\star=\min_{S\subseteq\{1,\ldots,m\}}\left\{|S|\;\middle|\;C_N(P_S)\ge\tau\right\}.
\label{eq:min_deletion_depth}
\end{align}
At this depth, at least one reduced condition satisfies the capacity criterion,
while the number of removed instruction units is minimized. We then select the
feasible condition with the highest early confidence:
\begin{equation}
S^\star\in\underset{S\subseteq\{1,\ldots,m\}:\,|S|=d^\star,\,
C_N(P_S)\geq\tau}{\arg\max}C_N(P_S),
\label{eq:capacity_compatible_prompt}
\end{equation}
where \(S^\star\) is the selected deletion set, and
\(P_s=P_{S^\star}\) denotes the resulting capacity-compatible condition.
The minimum deletion depth preserves as much of the complete prompt as
possible, while early confidence distinguishes feasible conditions at the
same depth.

Since optimization over \(\mathcal{P}(P)\) is combinatorial, we
approximate it with the confidence-guided beam search shown in
Figure~\ref{fig:framework}. The search explores increasing deletion depths
and stops at the first depth with a feasible condition, returning the
candidate with the highest \(C_N\).

\begin{table*}[t]
    \centering

    \small
    \setlength{\tabcolsep}{4pt}
    \renewcommand{\arraystretch}{1.12}

    \begin{tabularx}{\textwidth}{
        @{}
        >{\raggedright\arraybackslash}p{4.0cm}
        *{8}{Y}
        @{}
    }
        \toprule

        \multicolumn{1}{c}{
            \multirow{2}{*}{\textbf{Model}}
        }
        &
        \multicolumn{3}{c}{\textbf{Character Attributes}}
        &
        \multirow{2}{*}{
            \makecell[c]{\textbf{Character}\\\textbf{Locations}}
        }
        &
        \multicolumn{3}{c}{\textbf{Scene Attributes}}
        &
        \multirow{2}{*}{
            \makecell[c]{\textbf{Entity}\\\textbf{Relations}}
        }
        \\

        \cmidrule(lr){2-4}
        \cmidrule(lr){6-8}

        &
        \textbf{Object}
        &
        \textbf{Animal}
        &
        \textbf{Person}
        &
        &
        \textbf{Background}
        &
        \textbf{Light}
        &
        \textbf{Style}
        &
        \\

        \midrule

        Janus-Pro-1B
        & 63.32 & 68.39 & 50.14 & 42.29 & 89.13 & \textbf{93.14} & 72.75 & 27.78 \\

        Janus-Pro-7B
        & 70.63 & \textbf{78.11} & 51.89 & 54.03 & 91.53 & 90.24 & 74.27 & 33.03 \\

        VILA-U-7B
        & 39.38 & 59.03 & 31.90 & 20.25 & 54.73 & 80.26 & 60.51 & 15.41 \\


        X-Omni
        & 69.43 & 75.38 & 58.23 & 57.52 & 93.23 & 88.17 & 77.12 & 33.19 \\

        X-Omni + BoN-4
        & 70.86 & 74.27 & 58.51 & 57.27 & 92.51 & 86.62 & 77.47 & 33.50 \\

        \textbf{X-Omni + CAPD (Ours)}
        & \textbf{77.47} & 77.86 & \textbf{59.89} & \textbf{66.16} & \textbf{95.52} & 92.76 & \textbf{80.47} & \textbf{36.41} \\

        \bottomrule
    \end{tabularx}
    \caption{\textbf{Evaluation Results on the DetailMaster Benchmark.} Values represent accuracy percentages.}
    \label{tab:detailmaster}
\end{table*}

\begin{table*}[t]
    \centering

    \small
    \setlength{\tabcolsep}{3.5pt}
    \renewcommand{\arraystretch}{1.12}

    \begin{tabularx}{\textwidth}{
        @{}
        >{\raggedright\arraybackslash}p{3.7cm}
        *{10}{Y}
        @{}
    }
        \toprule

        \multicolumn{1}{c}{\textbf{Model}}
        &
        \textbf{Object}
        &
        \makecell[c]{\textbf{Back-}\\\textbf{ground}}
        &
        \textbf{Color}
        &
        \textbf{Texture}
        &
        \textbf{Lighting}
        &
        \textbf{Text}
        &
        \makecell[c]{\textbf{Compo-}\\\textbf{sition}}
        &
        \textbf{Pose}
        &
        \textbf{Effects}
        &
        \textbf{Avg.}
        \\

        \midrule

        Janus-Pro-1B
        & 2.26 & 3.00 & 2.98 & 3.29 & 2.81 & 1.74 & 2.71 & 1.86 & 1.62 & 2.47 \\

        Janus-Pro-7B
        & 2.63 & 3.14 & 3.41 & 3.51 & \textbf{3.58} & 1.76 & 3.06 & 1.99 & 1.71 & 2.75 \\

        VILA-U-7B
        & 2.19 & 2.82 & 3.25 & 3.25 & 2.89 & 1.53 & 2.47 & 1.62 & 1.42 & 2.38 \\

        X-Omni
        & 2.96 & 3.17 & 3.74 & 3.63 & 3.21 & 2.11 & 3.40 & 2.39 & 1.88 & 2.94 \\

        X-Omni + BoN-4
        & 2.95 & 3.19 & 3.72 & 3.64 & 3.33 & 1.95 & 3.35 & 2.24 & 1.76 & 2.90 \\

        \textbf{X-Omni + CAPD (Ours)}
        & \textbf{3.07} & \textbf{3.25} & \textbf{3.79} & \textbf{3.82} & 3.33 & \textbf{2.19} & \textbf{3.68} & \textbf{2.51} & \textbf{2.04} & \textbf{3.08} \\

        \bottomrule
    \end{tabularx}
    \caption{\textbf{Evaluation Results on the LongBench-T2I Benchmark.} Scores range from 1 to 5.}
    \label{tab:longbench_t2i}
\end{table*}

\smallskip
\noindent\textbf{Capacity-Referenced Residual Guidance.}
Although \(P_s\) lies within the reliable generation regime, using it alone may omit requirements removed from the complete prompt. We therefore use \(P_s\) as a capacity-feasible reference while retaining \(P\) as the complete semantic target.

Let \(g_\theta\) denote the UMM's logit mapping. Evaluating \(P\) and \(P_s\)
on the same history \(z_{<t}\), we define the full-prompt residual as
\begin{equation}
\boldsymbol{r}_t=g_\theta(P,z_{<t})-g_\theta(P_s,z_{<t}).
\label{eq:capacity_residual}
\end{equation}
The shared history isolates the residual induced by requirements omitted from
\(P_s\). We define the guided logits
\(\widetilde{\boldsymbol{\ell}}_t\) by adding this residual to the reference
logits:
\begin{equation}
\widetilde{\boldsymbol{\ell}}_t=g_\theta(P_s,z_{<t})+s\boldsymbol{r}_t,
\label{eq:capacity_guidance}
\end{equation}
where \(s\) controls the residual strength. The next token is sampled
from the distribution induced by
\(\widetilde{\boldsymbol{\ell}}_t\) and appended to the shared history,
keeping both conditions aligned along a single visual-token trajectory.


\smallskip
\noindent\textbf{Residual-Guided Decoding.}
Finally, the guided logits in Eq.~\eqref{eq:capacity_guidance} define the
next-token prediction, from which
\(z_t\sim\operatorname{Sample}(\widetilde{\boldsymbol{\ell}}_t)\).
The sampled token is appended to the history shared by \(P\) and \(P_s\),
keeping both conditions aligned along a single visual-token trajectory.
CAPD thus restores requirements absent from \(P_s\) while retaining its
reliable generation state, producing the final image through the original
autoregressive process without parameter updates.

\setcounter{topnumber}{4}
\setcounter{dbltopnumber}{3}
\setcounter{totalnumber}{6}
\renewcommand{\topfraction}{0.95}
\renewcommand{\dbltopfraction}{0.95}
\renewcommand{\textfraction}{0.05}
\renewcommand{\floatpagefraction}{0.85}
\renewcommand{\dblfloatpagefraction}{0.85}
\section{Experiments}

\subsection{Experimental Setup}

\paragraph{Datasets and Evaluation Metrics.}
We evaluate on DetailMaster~\cite{jiao2025detailmaster} and
LongBench-T2I~\cite{zhou2025draw}.
DetailMaster measures fine-grained character, scene, and relational
instruction following, while LongBench-T2I evaluates nine aspects spanning
objects, attributes, composition, text, and visual effects.
We report the official fine-grained dimensions and overall scores
where provided; LongBench-T2I scores range from 1 to 5.

\paragraph{Models.}
We compare Janus-Pro-1B, Janus-Pro-7B~\cite{chen2025januspro},
VILA-U-7B~\cite{wu2025vilau}, and X-Omni~\cite{geng2025xomni}.
Unless otherwise specified, CAPD is applied to X-Omni.
We also include X-Omni + BoN-4, which generates four independent candidates
and selects the one with the highest UnifiedReward score
~\cite{wang2025unifiedreward}.

\paragraph{Implementation Details.}
CAPD is training-free and keeps X-Omni frozen.
X-Omni generates $512\times512$ images as 1,024-token visual sequences.
Unless otherwise specified, we use $N_c=64$, $\tau=0.06$, $B=4$, and
$s=1.75$.
The threshold is calibrated from confidence--performance trends across
DSG-1K~\cite{cho2024dsg}, DPG-Bench~\cite{hu2024ella}, and DetailMaster, as
shown in Fig.~\ref{fig:motivation}(c,d). The prompt sets used for the benchmark evaluations (Tables~\ref{tab:detailmaster} and~\ref{tab:longbench_t2i}) and the controlled ablation (Table~\ref{tab:controlled_ablation}) are disjoint from the set used to calibrate $\tau$.
Each sentence is treated as an instruction unit.
Controlled comparisons use identical decoding settings and the same three random seeds; results are averaged over the three runs.


\begin{figure*}[t]
    \centering
    \includegraphics[width=0.90\textwidth]{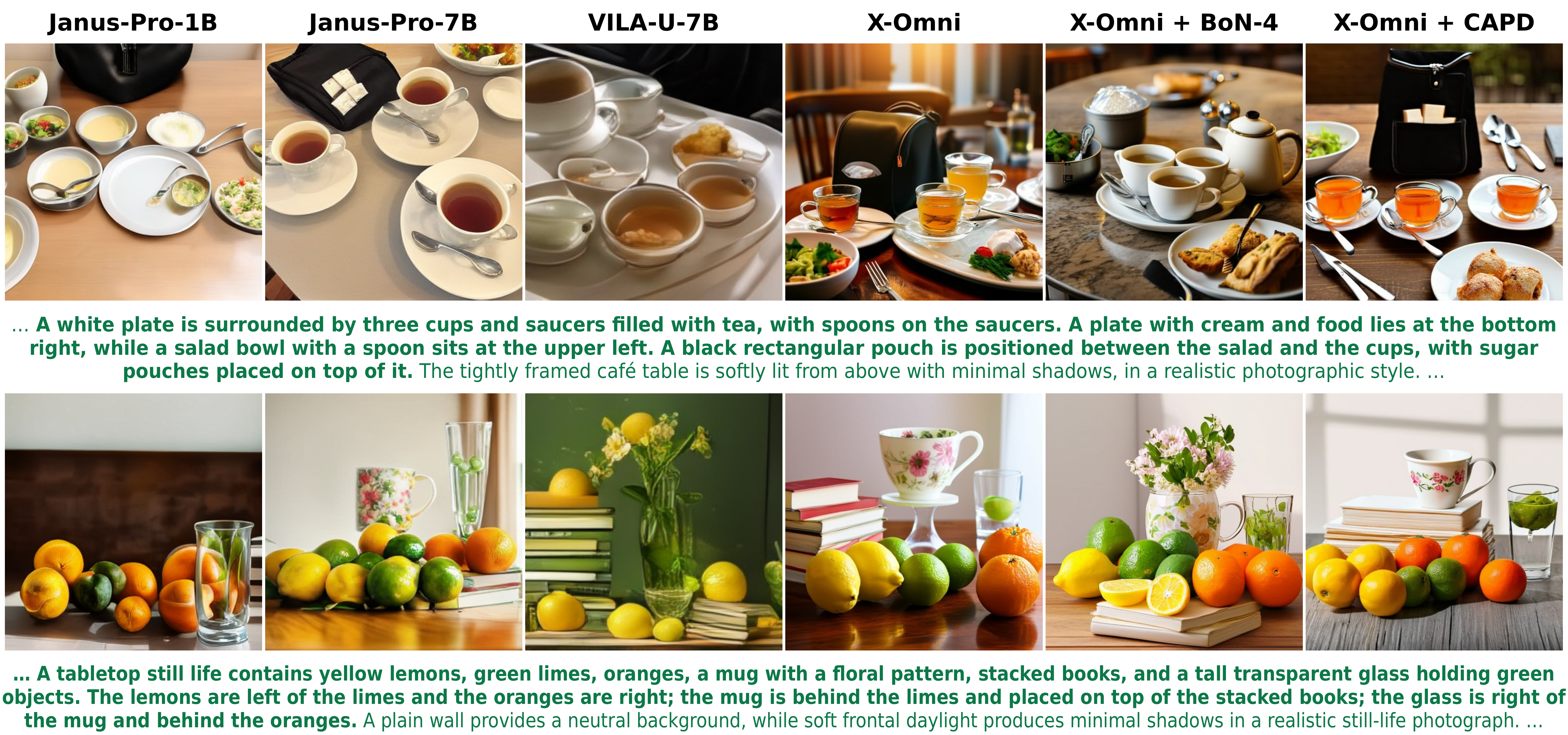}
    \caption{
\textbf{Qualitative comparisons on long and complex prompts.}
Compared with direct generation and other baselines, CAPD more faithfully
realizes fine-grained attributes and entity relations while preserving overall
scene composition---a combination that reflects stronger instruction-following
ability under densely specified visual constraints.
}
    \label{fig:qualitative_comparison}
\end{figure*}

\begin{figure}[t]
    \centering
    \includegraphics[width=\columnwidth]{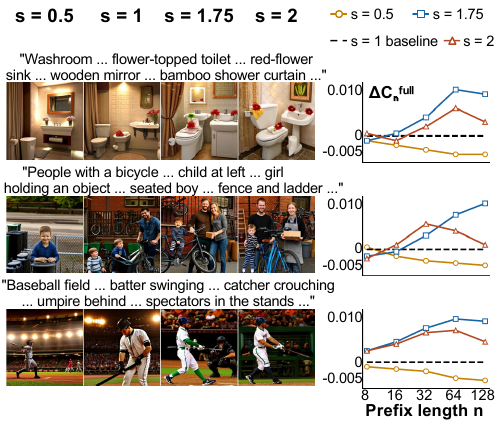}
    \caption{
\textbf{Effect of the residual-guidance scale \(s\).}
Each row shows a representative long-prompt case generated with
\(s\in\{0.5,1,1.75,2\}\), where \(s=1\) recovers direct full-prompt decoding.
The curves report
\(\Delta C_n^{\mathrm{full}}
= C_n^{\mathrm{full}}(s)-C_n^{\mathrm{full}}(1)\)
over shared visual-token histories.
Across these cases, \(s=1.75\) more consistently increases early full-prompt
confidence and realizes the specified constraints, whereas weaker or stronger
guidance is less reliable.
}
    \label{fig:guidance_scale}
\end{figure}

\subsection{Main Results}
\label{sec:main_results}

\paragraph{Benchmark Performance.}
Table~\ref{tab:detailmaster} and Table~\ref{tab:longbench_t2i} show that CAPD
performs consistently across the evaluated dimensions and remains competitive
across most categories.
On DetailMaster, the clearest gains appear in object attributes and character
locations, with consistent improvements in scene attributes and relations.
On LongBench-T2I, CAPD raises the average score from $2.94$ to $3.08$, with
notable gains in composition, texture, and visual effects.
Together, these gains cover both fine-grained local constraints and broader
scene-level criteria.
These results suggest that capacity-aware conditioning is useful when
fine-grained requirements and global scene constraints must be realized within
a single autoregressive trajectory.

Despite selecting among four independent generations, BoN-4 remains below CAPD
on both benchmarks and does not consistently improve direct X-Omni generation,
suggesting that the observed benefit is not explained by a larger sampling
budget alone.
Figure~\ref{fig:qualitative_comparison} shows representative cases in which
CAPD captures detailed attributes and relations while maintaining overall scene
composition.

\paragraph{Cross-Model Evaluation.}
Applying the same CAPD configuration to Janus-Pro-7B yields gains across all
evaluated character- and scene-level dimensions, with the largest difference
in character locations, as shown in Fig.~\ref{fig:threshold_analysis}(b).
This provides preliminary evidence of applicability to another compatible
discrete autoregressive generator, while broader generalization across
architectures and tokenization schemes remains to be examined.

\subsection{Analysis and Ablations}
\label{sec:analysis}

\paragraph{Controlled Ablation.}
Table~\ref{tab:controlled_ablation} isolates the contributions of
capacity-aware condition selection and residual guidance.
CAPD improves full-prompt decoding by $4.93$ points on initially infeasible
prompts while leaving feasible prompts unchanged, supporting early confidence
as a practical trigger for decomposition without unnecessary intervention.

\emph{Feasible Only} underperforms, confirming that the reduced condition
should serve as a reference rather than replace the complete prompt.
\emph{Unconditional Guidance} and \emph{Random Same-Depth} also remain below
CAPD, showing that neither generic guidance nor prompt shortening alone
explains the gain.
The improvement therefore appears to rely on jointly using a
capacity-feasible reference and the full-prompt residual during decoding,
rather than either component in isolation.

\begin{figure}[t]
    \centering
    \includegraphics[width=\linewidth]{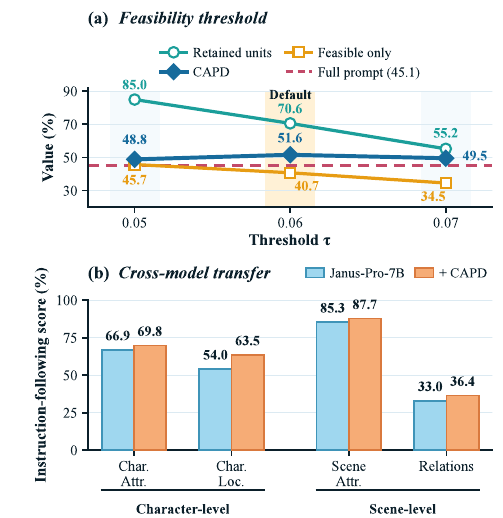}
\caption{
\textbf{Feasibility-threshold sensitivity and cross-model transfer.}
\textbf{(a)} Effect of the feasibility threshold $\tau$ on the percentage of retained instruction units and instruction-following performance. Increasing $\tau$ induces stronger decomposition and reduces \emph{Feasible Only} performance, whereas CAPD remains consistently above direct full-prompt generation; $\tau=0.06$ is used by default.
\textbf{(b)} Transfer to Janus-Pro-7B. CAPD improves character attributes and locations, scene attributes, and relations over direct generation, supporting its transferability beyond the primary X-Omni setting.
}
\label{fig:threshold_analysis}
\end{figure}

\paragraph{Efficiency of Prefix-Based Diagnosis.}
Table~\ref{tab:prefix_efficiency} evaluates prefix-based diagnosis from
per-candidate computation to complete-method overhead.
Prefix generation and confidence computation are normalized by a complete
1,024-token rollout, used only as a computational reference.
A 64-token diagnosis costs $5.48\%$ of a full rollout, while even a 512-token
prefix costs only $48.79\%$, avoiding repeated full-trajectory generation
across beam candidates.
Under the same order-preserving deletion space, feasibility criterion, and
stopping rule, confidence-guided condition discovery requires $0.46\times$ the
cost of random deletion, isolating the benefit of confidence-based ranking.
Including all candidate diagnoses and dual-branch guided generation, CAPD
requires $1.81\times$ the cost of direct generation, keeping the overall
overhead below $2\times$.


\paragraph{Effect of the Feasibility Threshold.}
Figure~\ref{fig:threshold_analysis}(a) shows how the feasibility threshold
controls the balance between semantic preservation and realization
reliability.
As $\tau$ increases, CAPD retains fewer instruction units, producing a simpler
reference condition.
The corresponding decline of \emph{Feasible Only} confirms that increasingly
aggressive decomposition removes requirements needed for complete instruction
following.
Residual guidance recovers much of this lost information, but the resulting
performance remains non-monotonic: a weak threshold leaves greater realization
burden in the reference, whereas an overly strict threshold removes more
semantic context than the residual can reliably restore.
The calibrated setting $\tau=0.06$ lies in a favorable operating region,
retaining sufficient prompt content while providing a more reliable generation
reference.
Thus, $\tau$ regulates a preservation--feasibility trade-off rather than a
score to be maximized.

\begin{table}[t]
    \centering

    \small
    \setlength{\tabcolsep}{3.5pt}
    \renewcommand{\arraystretch}{1.08}

    \begin{tabular}{@{}lcccccc@{}}
        \toprule
        $N_c$
        & 16
        & 32
        & 64
        & 128
        & 256
        & 512 \\
        Cost (\%)
        & 1.80
        & 3.02
        & 5.48
        & 10.57
        & 21.24
        & 48.79 \\
        \midrule
        \multicolumn{7}{@{}l@{}}{
            \textit{Relative computational cost}
        } \\[-1pt]
        \multicolumn{2}{@{}l}{Condition selection}
        & \multicolumn{1}{l}{\textbf{$0.46\times$}}
        & \multicolumn{4}{l@{}}{of random deletion} \\
        \multicolumn{2}{@{}l}{Overall method}
        & \multicolumn{1}{l}{\textbf{$1.81\times$}}
        & \multicolumn{4}{l@{}}{of direct generation} \\
        \bottomrule
    \end{tabular}
    \caption{
    \textbf{Efficiency of Prefix-Based Diagnosis.}
    Prefix cost includes visual-prefix generation and confidence computation
    and is normalized by a complete 1,024-token visual trajectory
    ($100\%$).
    The condition-selection and overall costs are normalized by random deletion
    and direct full-prompt generation, respectively.
    }
    \label{tab:prefix_efficiency}
\end{table}

\paragraph{Residual-Guidance Behavior.}
Figure~\ref{fig:guidance_scale} examines how the guidance scale affects
early-token predictions and the resulting constraint realization.
At $s=1$, Eq.~\eqref{eq:capacity_guidance} reduces exactly to direct
full-prompt decoding.
Values below one interpolate between the capacity-feasible and full-prompt
predictions, attenuating the residual contribution and potentially yielding
incomplete constraint realization.
Values above one extrapolate beyond the full-prompt prediction along the same
residual direction, amplifying the contrast between the two conditioned
predictions.

The confidence curves are computed on shared visual-token histories, controlling
for variation across independently sampled trajectories and isolating the
distributional effect of changing $s$.
Across the representative cases, $s=1.75$ yields a sustained positive shift in
early full-prompt confidence and more complete realization of the specified
constraints.
Increasing the scale to $s=2$ does not consistently strengthen either effect,
indicating that the benefit of residual extrapolation is not monotonic in its
magnitude.
Together, the confidence responses and corresponding generations support
moderate residual guidance that balances the capacity-feasible reference and
the full-prompt direction, rather than maximizing guidance strength or
prediction confidence.

\begin{table}[t]
    \centering
    \small
    \setlength{\tabcolsep}{3.2pt}
    \renewcommand{\arraystretch}{1.08}

    \begin{tabular}{@{}lcccc@{}}
        \toprule
        Method
        & All $\uparrow$
        & \makecell{Initially\\Feasible $\uparrow$}
        & \makecell{Initially\\Infeasible $\uparrow$}
        & $\Delta_{\mathrm{inf.}}$ $\uparrow$ \\
        \midrule

        Full Prompt
        & 69.03
        & 70.29
        & 68.84
        & -- \\
        \midrule

        Feasible Only
        & 67.94
        & 70.29
        & 67.59
        & $-1.25$ \\

        Unconditional Guidance
        & 69.86
        & 69.84
        & 69.86
        & $+1.02$ \\

        Random Same-Depth
        & 70.36
        & 70.29
        & 70.37
        & $+1.53$ \\

        \textbf{CAPD}
        & \textbf{73.32}
        & 70.29
        & \textbf{73.77}
        & \textbf{+4.93} \\
        \bottomrule
    \end{tabular}

    \caption{
    \textbf{Controlled ablation on DetailMaster with X-Omni.}
    Scores are reported overall and by full-prompt feasibility under the
    calibrated threshold.
    \emph{Feasible Only} uses the selected feasible condition;
    \emph{Unconditional Guidance} uses an empty-text reference; and
    \emph{Random Same-Depth} uses a random reduction at the same deletion depth.
    $\Delta_{\mathrm{inf.}}$ denotes the change from Full Prompt on initially
    infeasible prompts.
    }
    \label{tab:controlled_ablation}
\end{table}

\section{Conclusion}

We frame long-prompt image generation in terms of instruction realization
capacity, distinguishing prompt acceptance from reliable single-pass
realization.
Our analysis links early visual-token confidence to prompt difficulty and
instruction-following performance.
The dominant influence of early visual tokens on subsequent generation further
enables efficient diagnosis from a short prefix.
CAPD uses confidence-guided decomposition to construct a minimally reduced,
capacity-feasible reference and residual guidance to retain the complete prompt
as the semantic target, without updating the generator.
Across two benchmarks, CAPD consistently improves fine-grained attributes,
relations, and composition; component ablations support both designs, while
experiments on Janus-Pro-7B provide evidence of cross-model transfer.
More broadly, these results support capacity-aware conditioning as a practical
inference-time principle for improving the reliability of long-prompt generation in
compatible discrete autoregressive models.

\bibliography{aaai2027}


\end{document}